\documentclass{svproc}
\usepackage{url}
\usepackage{graphicx}
\usepackage{float}
\usepackage{amsmath,amssymb}
\usepackage{booktabs}
\usepackage{array}
\usepackage{textcomp}
\usepackage{adjustbox}
\usepackage{subcaption}

\newcommand{\etal}{\textit{et al.}}

\begin{document}
\mainmatter              
\title{Infusing Visuophysical Object-World Properties into Generalized Feature Extraction Image Encoders}
\titlerunning{Infusing Visuophysical Object-World Properties}  
%
\author{Paul Koch\inst{1} \and Jörg Krüger\inst{1,2}}

%
\authorrunning{Paul Koch and Jörg Krüger} 
%
%
\institute{Fraunhofer IPK, Berlin, Germany\\
\email{paul.koch@ipk.fraunhofer.de},\\ \url{https://www.ipk.fraunhofer.de/en.html}
\and
TU-Berlin, Berlin, Germany\\
\email{joerg.krueger@tu-berlin.de}, \\ \url{https://www.tu.berlin/en/iat}
}

\maketitle              

\begin{abstract}
Pretrained vision encoders excel at semantic discrimination but systematically lack physically grounded object representations: metric depth, complete 3D shape including occluded geometry, and object-level properties such as center of mass are absent from their latent spaces because these concepts were never part of their training objective. Motivated by WYSIATI
(\emph{What You See Is All There Is}), we investigate whether dedicated property supervision can make such information deliberately more accessible to downstream models to guide model decision making and increase performance and robustness. We introduce \textbf{infusion learning}, a modular pretraining paradigm that attaches a hierarchical Deformable DETR encoder-decoder to a frozen RGBD backbone and trains it via dedicated geometric objectives to extract per-instance visuophysical properties (visually inferable physical properties): 3D position, scale, visibility, surface point cloud, and volume. On zero-shot GraspNet evaluation, object tokens increase grasp-pose Close\% from $3.98\% \to 6.11\%$, a gain of $2.13\,$pp. With the encoder stack frozen, only policy heads trained supervised on ManiSkill demonstrations achieve a mean success rate of $38.28\%$ across three reported tasks, a $20.95\,$pp gain compared with $17.33\%$ for the DINOv2-RGB baseline. Our ablation signals that the geometric scaffold provided by the object-property head is correlated with zero-shot transfer improvement, while leaving in-distribution performance unchanged.

\end{abstract}

\section{Introduction}
\label{sec:intro}
Vision-language-action models (VLAs) such as RT-2~\cite{rt2}, $\pi_0$~\cite{pi0_paper}, and GR00T~\cite{groot} represent the current frontier of generalist robot manipulation. Yet a recent diagnostic study by Yang~\etal~\cite{yang2026GeoVLAs} reveals a structural deficit at their perception layer: the depth-estimation RMSE of GR00T's encoder is $0.92\,$m, more than $2\times$ worse than the VGGT geometric foundation model ($0.41\,$m). This gap does not close through VLA finetuning because it is an \emph{upstream encoder problem}: the CLIP- and SigLIP-based encoders that drive these systems are optimized for semantic category discrimination, not for the metric geometry and object-level physical properties that manipulation requires.

Kahneman's WYSIATI~\cite{kahneman_thinking_2012} principle (\emph{What You See Is All There Is}) motivates our perspective (axiom). We argue that a model's predictions depend on the information available to it and on what it has learned from training. Pretrained image features may retain cues relevant to metric depth, 3D shape, and object position without exposing these properties explicitly or making them easy for a downstream head to use. We therefore investigate whether dedicated property supervision can extract and organize such cues into
object-level representations, which increase downstream task performance and robustness.

\textbf{Beyond WYSIATI: structural limits of end-to-end finetuning:} The WYSIATI argument complements a broader body of evidence that scaling end-to-end training on pixels and task labels is not sufficient to obtain robust, physically grounded perception. Torralba and Efros~\cite{torralba2011unbiased} show that standard computer vision datasets exhibit strong sampling bias: models learn to rely on contextual shortcuts that work within a benchmark but fail in new environments. Geirhos~\etal~\cite{geirhos2020shortcut} formalize this as \emph{shortcut learning}: deep networks minimize loss by exploiting spurious correlations (textures, backgrounds) instead of causal structure (object shape), and these shortcuts systematically break under distribution shift. Gulrajani and Lopez-Paz~\cite{gulrajani2021domainbed} demonstrate that most domain-generalization algorithms do not outperform plain ERM when evaluated fairly across benchmarks, suggesting that current training paradigms are fundamentally limited in their ability to learn invariant structure from biased data. For pretrained encoders, Mukhoti \etal~\cite{cripple_foundationmodels} and Driess \etal~\cite{knowledgeinsulation} show that end-to-end finetuning on downstream tasks can \emph{cripple} the generalization properties of foundation models: gradients from task-specific heads overwrite upstream features, and VLAs co-trained with action experts lose language-following and visual capabilities compared to their frozen counterparts. Parisi \etal~\cite{Unsurprising} similarly find that naive pretrained encoders underperform simple baselines in control tasks until their representations are carefully adapted. Taken together, these results indicate that simply “finetuning harder” is a doomed strategy for injecting new knowledge: it solves the training task at the cost of degrading the encoder’s broader competence. This motivates \emph{modular} pretraining paradigms that enrich encoders with targeted knowledge while preserving their generalization, rather than relying on monolithic end-to-end updates. Infusion learning is such a paradigm for physical object-world knowledge.

\textbf{Prior work} addresses this deficit in two ways. \emph{Geometry-aware pretraining}~\cite{depthanythingv2,fit3d,dune,dust3r} injects scene-level depth or cross-view structure into a RGB encoder via auxiliary objectives or teacher distillation. \emph{Knowledge insulation}~\cite{knowledgeinsulation} preserves pretrained representations during downstream finetuning. Both are complementary but leave a gap: no method explicitly targets \emph{object-level} physical properties --- 3D shape including occluded surfaces, spatial extent, and CoM --- as modular pretraining targets that transfer across diverse downstream tasks.

We propose \textbf{infusion learning}, a staged, modular pretraining paradigm that: A)~keeps the pretrained encoder \emph{frozen}, preserving its generalization properties~\cite{cripple_foundationmodels}; B)~attaches a hierarchical Deformable DETR~\cite{DeformableDETR} encoder-decoder in the latent space; C)~trains this module via dedicated geometric objectives to extract per-instance visuophysical properties from the frozen image feature maps. The resulting per-object token sequence --- detection, position, visibility, scale, shape, and volume --- constitutes a physically grounded observation representation that can be consumed by downstream decoders without re-deriving these properties from task-specific data.

\textbf{Contributions:} \textbf{(i)}~\textbf{Infusion learning}: a principled paradigm for injecting visuophysical object-world properties into frozen vision encoders via modular latent-space pretraining. \textbf{(ii)}~A hierarchical Deformable DETR infusion module implementing five geometric pretraining objectives, evaluated across object detection, zero-shot SE(3) grasping pose estimation, and robotic policy learning (\S\ref{sec:experiments}). Our ablation associates the infused object-property head as the specific source of zero-shot transfer improvement --- improving policy learning by $17.33\%\to38.28\%$ ($+20.95\,$pp) on average --- and shows a zero-shot Close\% grain from $3.98\% \to 6.11\%$ ($+2.13\,$pp). \textbf{(iii)}~\textbf{Proof-of-concept for a new training paradigm.} We treat infusion learning itself as the primary object of study and provide an initial, cross-task proof-of-concept that such modular physical pretraining changes downstream generalization behavior. Rather than optimizing for state-of-the-art performance on any single benchmark (detection, shape, grasping, ManiSkill), we design ablations that keep the encoder stack frozen and vary only the presence or absence of infused object-property heads. The grasping ablation shows a small in-distribution difference alongside a larger zero-shot difference, while the policy experiments show higher average success with object-property tokens across the three reported tasks.

\section{Related Work}
\label{sec:related}

\paragraph{Foundation Models for Vision.} SSL pretrained encoders (DINOv2~\cite{DINOv2}, EVA-02~\cite{eva02}, SigLIP2~\cite{siglip2}) provide highly transferable features that support classification, detection, and segmentation without finetuning. CLIP~\cite{clip} and SigLIP~\cite{siglip} align these features to language semantics. All of these models are trained on objectives that reward \emph{categorical} discrimination; none provides a training signal for metric geometry or object-level physical properties.

\paragraph{Geometry-Aware Pretraining.} MiDaS~\cite{MiDaS}, AdaBins~\cite{Adabins}, and Depth Anything V2~\cite{depthanythingv2} inject depth understanding into RGB encoders via monocular estimation objectives. CroCo~\cite{crocov1,crocov2}, DUSt3R~\cite{dust3r}, and MASt3R~\cite{MASt3R} use cross-view completion and dense pointmap regression to add 3D scene structure. FIT3D~\cite{fit3d} and DUNE~\cite{dune} distill geometric teachers into
general-purpose encoders. Crucially, all of these operate at the \emph{scene level}: they encode global depth structure but do not decompose scenes into individual objects with explicit physical properties. Our infusion module operates at the \emph{object level} and explicitly targets shape, scale, CoM, visibility, and volume.

\paragraph{Multi-Modal Encoders.} MultiMAE~\cite{multimae}, Omnivore~\cite{OmniVore}, OmniVec~\cite{OmniVec}, and OmniVec2~\cite{OmniVec2} process depth
alongside RGB via multi-task or contrastive pretraining. We build on our prior work~\cite{koch2025vanishingdepth} (Vanishing Depth; VD), which shows that separately pretrained depth adapters using sinusoidal depth preprocessing (SDP) improve multi-task RGBD performance over joint training. The VD encoder provides our backbone; the present work adds the object-level infusion layer on top.

\paragraph{Object Detection and Instance Understanding.} Faster R-CNN~\cite{FasterRCNN} and YOLO~\cite{yoloHist} detect object instances via anchor-based proposals. DETR~\cite{DetrOri} and Deformable DETR~\cite{DeformableDETR} reformulate detection as set prediction, eliminating anchor hyperparameters. PoET~\cite{PoET} extends this to 6D pose regression. Our infusion module adopts the Deformable DETR architecture and extends it beyond detection to explicit physical property prediction.

\paragraph{6-DoF Grasping Pose Estimation.} GraspNet-1B~\cite{GraspNetDs} provides the dominant benchmark; AnyGrasp~\cite{anygrasp} and Contact-GraspNet~\cite{sundermeyer2021contactgraspnet} achieve strong real-world performance via full in-domain training. Transformer-based grasp decoders~\cite{grasp_tf_1,grasp_tf_3} apply set-prediction architectures to 6-DoF grasp regression. All rely on the encoder to supply physically grounded features --- a requirement our infusion module is designed to satisfy.

\paragraph{Robot Policy Learning.} Diffusion Policy~\cite{diffusionpolicy}, 3D Diffusion Policy (DP3D)~\cite{DP3D}, and RISE~\cite{rise} achieve strong short-horizon manipulation via imitation learning on frozen or finetuned encoders. Knowledge insulation~\cite{knowledgeinsulation} formalities the finding that finetuning corrupts pretrained generalization; infusion learning is complementary: it enriches the encoder before any downstream adaptation.

\paragraph{Distinction from Multi-Task Learning.} Infusion learning differs from multi-task finetuning in three ways: (i)~the backbone is \emph{frozen} throughout, so no gradients corrupt pretrained features; (ii)~the infusion targets (\emph{physical concepts}) are distinct from downstream task targets (\emph{poses, actions}); (iii)~the infusion module is trained once and reused modularly across all downstream tasks without re-training or finetuning.

\section{Infusion Learning of Visuophysical Object-World Properties}
\label{sec:method}
We define a \emph{visuophysical property} as any object attribute that is (a)~in principle observable or inferable from visual sensor data and (b)~physically grounded in the object's geometry, material, or kinematic state rather than in its semantic category. Motivated by WYSIATI~\cite{kahneman_thinking_2012}, we distinguish between cues retained implicitly in encoder features and explicit object-property predictions derived from those features. Infusion learning trains a module to make selected properties deliberately more accessible without modifying the upstream encoder. Let $\mathcal{E}_\theta$ denote a frozen pretrained RGBD encoder producing multi-scale feature maps $\{F_l\}_{l=1}^{4}$, $F_l \in \mathbb{R}^{B \times C \times H_l \times W_l}$. Standard downstream adaptation trains a task head $\mathcal{D}_\phi: \{F_l\} \rightarrow \hat{y}$ directly on task labels $y$ (e.g., grasping poses, action trajectories). This head must \emph{re-derive} all necessary physical reasoning from $\{F_l\}$ and $y$ alone: sufficient for in-distribution scenes but brittle for novel objects and environments where statistical shortcuts fail to extrapolate.

Infusion learning inserts a pretraining stage before task adaptation:
\begin{equation}
  \mathcal{G}_\psi\;:\;\{F_l\} \longrightarrow \{\tau_k\}_{k=1}^{K},
\end{equation}
where $\mathcal{G}_\psi$ is the infusion module trained on \emph{physical ground truth} $\{p_k\}_{k=1}^{K}$ derived from simulation, and $\tau_k \in \mathbb{R}^{d}$ is a per-instance visuophysical token encoding object identity, 3D position, scale, visibility, shape, and volume. The downstream head then consumes both $\{F_l\}$ and $\{\tau_k\}$:
\begin{equation}
  \hat{y} = \mathcal{D}_\phi\!\bigl(\{F_l\},\,\{\tau_k\}\bigr).
\end{equation}
Because $\mathcal{G}_\psi$ operates on frozen features, it cannot recover instance-specific evidence discarded by the backbone. It can, however, combine retained cues with priors learned during property pretraining to produce explicit object-property predictions. Predictions of occluded geometry therefore remain uncertain when the input does not uniquely determine the hidden shape.

\subsection{Infusion Module Architecture}
\label{sec:architecture}

\paragraph{Stage 0 --- RGBD Image Encoder.} We use the Vanishing Depth encoder~\cite{koch2025vanishingdepth}, which fuses a frozen DINOv2-Base ViT-B/14~\cite{DINOv2} with a depth adapter pretrained with sinusoidal depth preprocessing (SDP) and a multi-scale scale-invariant reconstruction loss, yielding density- and distribution-invariant metric depth features. Both encoders are \emph{frozen} throughout infusion training. The fused feature maps $F_l \in \mathbb{R}^{B \times 2C \times H_l \times W_l}$ are projected via $1{\times}1$ convolutions before the infusion module.

\begin{figure}
    \centering
    \includegraphics[width=1.0\linewidth]{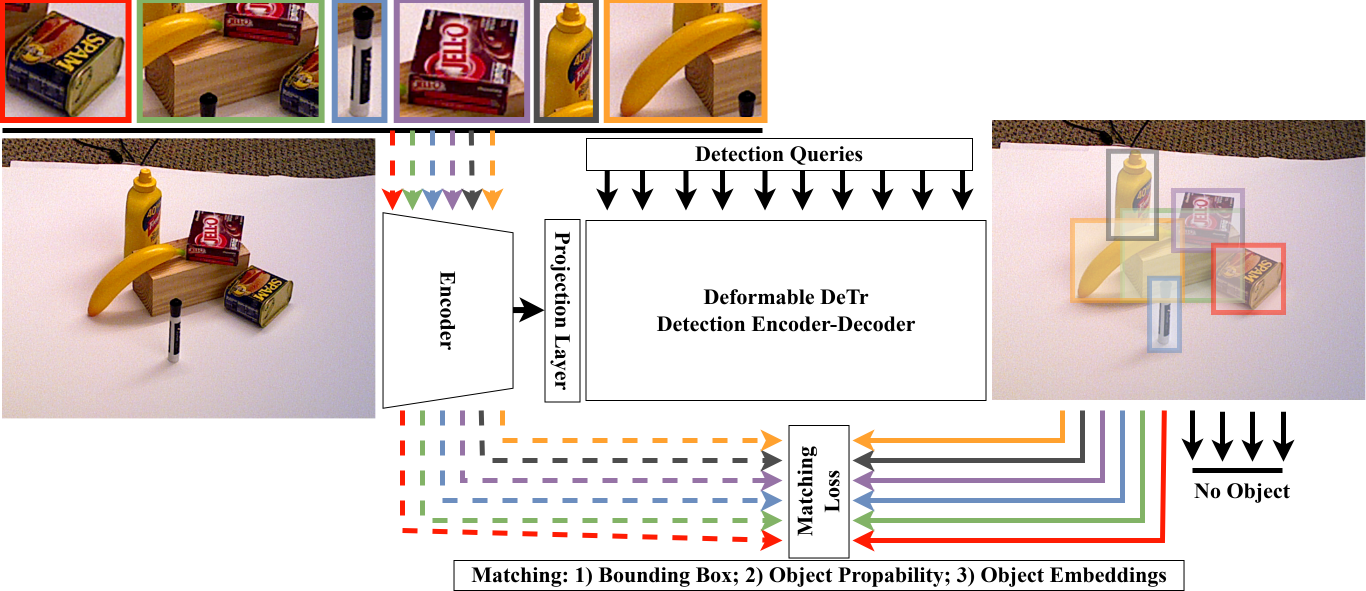}
    \caption{\textbf{Stage 1 --- Detection Decoder} we pretrain the detection stage and use the DINOv2 encoder to distill the CLS-embeddings into the detection proposals.}
    \label{fig:generalizedObjectDetection}
\end{figure}

\paragraph{Stage 1 --- Detection Decoder.} A 6-layer multi-scale deformable self-attention encoder refines the projected feature pyramid; a 6-layer decoder with $Q_\text{det}=300$ learned object queries produces per-slot bounding boxes and binary objectness logits via Hungarian-matched set-prediction. Detection is formulated as object-agnostic binary classification (background vs.\ object) to remain category-independent. A DINOv2 CLS-embedding distillation head provides semantic disambiguation via cosine similarity loss. The training pipeline is illustrated in Fig.~\ref{fig:generalizedObjectDetection}.

\paragraph{Stage 2 --- Object-Property Decoder.} The top-$K=30$ detection slots are passed as context queries to a second 6-layer Deformable DETR decoder at $d_\text{obj}=512$. Each slot is expanded into $1 + Q_\text{obj}=8$ sub-tokens, one per visuophysical property (Table~\ref{tab:tokens}). The full encoder stack totals ${\sim}300$\,M parameters: $86$\,M (DINOv2-B), $86$\,M (depth adapter), and ${\sim}128$\,M (infusion module); the first $172$\,M are frozen throughout.

\begin{table}[h]
  \centering
  \caption{\textbf{Visuophysical Property Tokens.} Each detection slot is expanded by sub-tokens, all derivable from current datasets at scale.}
  \label{tab:tokens}
  \setlength{\tabcolsep}{4pt}
  \small
  \begin{tabular}{c l l}
    \toprule
    \textbf{Idx} & \textbf{Head} & \textbf{Physical Target} \\
    \midrule
    0     & Context    & Aggregated detection feature \\
    1     & Position   & 3D centroid $\hat{\mathbf{t}} \in \mathbb{R}^3$ (m) \\
    2     & Visibility & Occlusion fraction $\hat{v} \in [0,1]$ \\
    3     & Scale      & Max bounding-box edge $\hat{s}$ (m) \\
    4--6  & Shape (3)  & Norm.\ surface point cloud $\hat{\mathcal{P}} \in \mathbb{R}^{512 \times 3}$ \\
    7     & Volume     & Convex-hull occupancy $\hat{\omega} \in [0,1]$ \\
    \bottomrule
  \end{tabular}
\end{table}

\begin{figure}[t]
  \centering
  \includegraphics[width=1.0\linewidth]{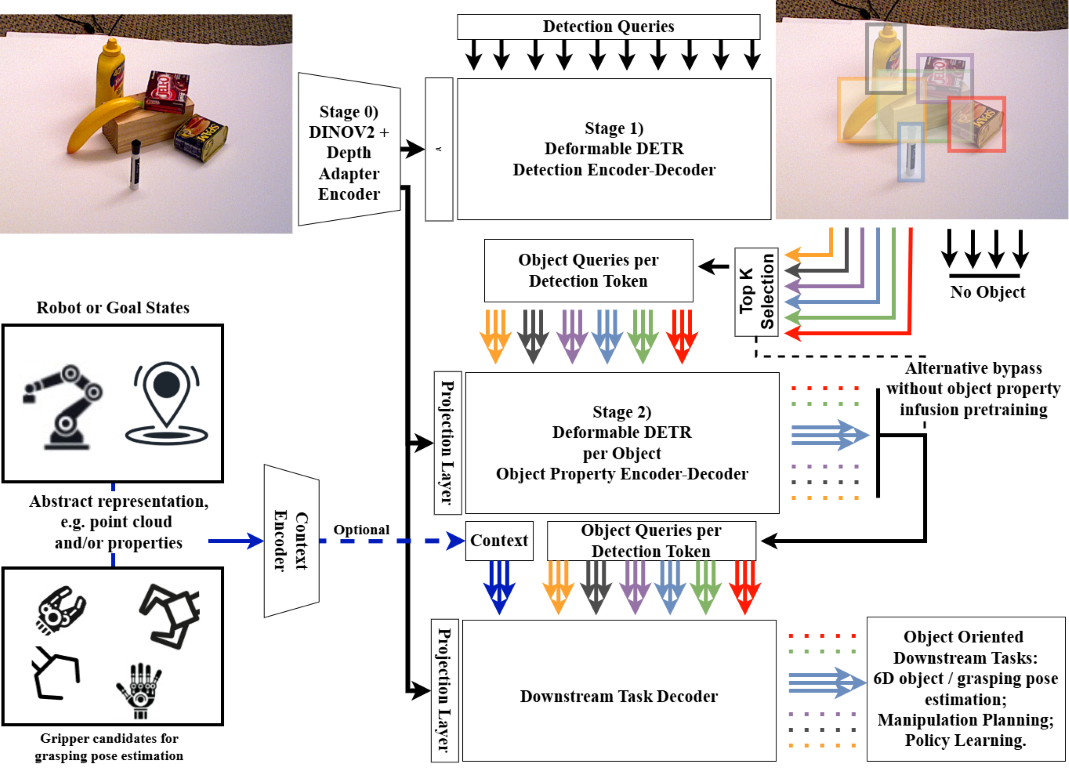}
  \caption{\textbf{Infusion Learning Overview.}
    A frozen RGBD backbone (DINOv2 + depth adapter) feeds a hierarchical Deformable DETR encoder-decoder trained to detect objects and predict per-instance visuophysical properties. The backbone is never updated; only the infusion module receives gradients. The downstream task decoder consumes image feature tokens from the frozen backbone and visuophysical object tokens from the infusion module, optionally conditioned on robot states, goal states, or gripper embeddings.}
  \label{fig:overview}
\end{figure}

\paragraph{Stage 3 --- Task Heads.} Downstream task heads (e.g., a Deformable DETR grasp decoder or a Cross-Attention Diffusion Policy head) receive both the frozen feature pyramid $\{F_l\}$ and the visuophysical token sequence $\{\tau_k\}$. Both head types evaluated in \S\ref{sec:experiments} are trained independently with all upstream stages frozen, demonstrating modular reusability. See Fig.~\ref{fig:overview} for the pipeline illustration.

\subsection{Training Objectives}
\label{sec:losses}

\paragraph{Detection Loss.}
Standard Deformable DETR loss~\cite{DeformableDETR}:
\begin{equation}
  \mathcal{L}_\text{det} =
  \lambda_\text{cls}\mathcal{L}_\text{FL} +
  \lambda_\text{bbox}\mathcal{L}_\text{L1} +
  \lambda_\text{GIoU}\mathcal{L}_\text{GIoU},
\end{equation}
with sigmoid focal loss~\cite{FasterRCNN} ($\alpha{=}0.25$,
$\gamma{=}2$), $\ell_1$ box regression, and GIoU~\cite{DetrOri}.
Weights: $\lambda_\text{cls}{=}1.0$, $\lambda_\text{bbox}{=}5.0$,
$\lambda_\text{GIoU}{=}2.0$.

\paragraph{Visuophysical Property Loss.}
\begin{equation}
  \mathcal{L}_\text{obj} =
  \lambda_s\mathcal{L}_\text{scale} +
  \lambda_p\mathcal{L}_\text{pos} +
  \lambda_v\mathcal{L}_\text{vis} +
  \lambda_\mathcal{P}\mathcal{L}_\text{shape} +
  \lambda_\omega\mathcal{L}_\text{vol},
\end{equation}
where $\mathcal{L}_\text{scale}$ and $\mathcal{L}_\text{pos}$ are MSE, $\mathcal{L}_\text{vis}$ and $\mathcal{L}_\text{vol}$ are BCE, and $\mathcal{L}_\text{shape}$ is symmetric Chamfer distance~\cite{pointnet} augmented with diversity and repulsion terms:
\begin{equation}
  \mathcal{L}_\text{shape} =
  \mathcal{L}_\text{CD} +
  \lambda_\text{div}\mathcal{L}_\text{div} +
  \lambda_\text{rep}\mathcal{L}_\text{rep}.
\end{equation}
Weights: $\lambda_s{=}50$, $\lambda_p{=}100$, $\lambda_v{=}5$, $\lambda_\mathcal{P}{=}10$, $\lambda_\omega{=}1$. All ground-truth targets are derived analytically from CAD meshes and simulation state --- no manual physical annotation is required. The CoM is approximated as the geometric centroid under uniform density, exact for homogeneous rigid objects and a first-order approximation for heterogeneous assemblies (limitation~\S\ref{sec:discussion}).

\paragraph{Iterative Shape Refinement.} The shape sub-head initializes from a fixed 512-point Fibonacci sphere $\mathcal{S}_\text{Fib}$ (non-trainable buffer) and iteratively refines it across decoder layers via gain-scaled residuals:
\begin{align}
  \hat{\mathcal{P}}^{(0)} &=
    \mathcal{S}_\text{Fib} + g^{(0)}\,\Delta\hat{\mathcal{P}}^{(0)}, \\
  \hat{\mathcal{P}}^{(l)} &=
    \hat{\mathcal{P}}^{(l-1)} + g^{(l)}\,\Delta\hat{\mathcal{P}}^{(l)},
  \quad l=1,\ldots,5,
\end{align}
mirroring Deformable DETR's iterative bounding-box refinement. The Fibonacci initialization provides uniform coverage; the resulting convex-object bias is an acknowledged limitation (\S\ref{sec:discussion}). All other property and grasping pose heads use the same iterative refinement logic.

\subsection{Training Data}
\label{sec:data}

We train on GraspIT~\cite{koch2026graspit} and BOP~\cite{BoP23}. GraspIT features 264,960 annotated RGBD frames across 1,035 Isaac Sim tabletop scenes and 100 real-world scenes, carrying per-instance segmentation masks, 6-DoF object poses, complete 3D surface point clouds from CAD, analytically derived physical properties (centroid, extent, volume), and ${\sim}2.3$\,M physically validated 6-DoF grasps. Objects are drawn from the ABC dataset~\cite{abcDS}
(${\sim}7.4$k unique identities), ensuring diversity that prevents shortcut learning. BOP~\cite{BoP23} adds ${\approx}614$k RGBD frames with broader real-object and scenery coverage; we use its 6D pose annotations to generate detection and property targets. GraspNet-1B is reserved for zero-shot evaluation. ManiSkill data are not used to train the infusion module, and are only used to train the downstream policy heads on the frozen encoder stack.

\paragraph{Training Configuration.} The detection head trains 50/50 on GraspIT and BOP for 150 epochs (AdamW, lr\,$=10^{-5}$, batch\,$=128$, $490{\times}644$). The object-property head trains subsequently with identical settings; backbone and detection head remain frozen. All experiments use four NVIDIA RTX~6000~ADA ($4{\times}48$\,GB).

\section{Downstream Task Evaluation}
\label{sec:experiments}
We evaluate infusion learning across three downstream tasks: object detection (\S\ref{sec:det_results}), 6-DoF grasping pose estimation (\S\ref{sec:grasp_results}), and robotic policy learning (\S\ref{sec:policy_results}). All experiments keep the backbone \emph{frozen}; only lightweight
downstream heads are trained.

\subsection{Object Detection}
\label{sec:det_results}
\begin{table}[h]
  \centering
  \caption{\textbf{Detection AP (COCO metrics).} $\dagger$: zero-shot. $\mathcal{L}_\text{sem}$: DINOv2 CLS distillation loss; stratifies domains from textured (ycbv) to textureless (lm).}
  \label{tab:detection}
  \setlength{\tabcolsep}{4pt}
  \small
  \begin{tabular}{lcccc}
    \toprule
    \textbf{Dataset}
      & \textbf{AP} & \textbf{AP$_{50}$}
      & \textbf{AR@100} & $\mathcal{L}_\text{sem}\!\downarrow$ \\
    \midrule
    GraspIT val          & 0.496 & 0.767 & 0.568 & 0.065 \\
    GraspNet val$^\dagger$& 0.475 & 0.730 & 0.613 & 0.201 \\
    BOP val (mean)       & 0.482 & 0.703 & 0.664 & 1.427 \\
    \quad ycbv           & 0.794 & 0.968 & 0.840 & 0.029 \\
    \quad hb             & 0.605 & 0.820 & 0.711 & 0.241 \\
    \quad ipd            & 0.186 & 0.376 & 0.480 & 1.765 \\
    \quad lm             & 0.135 & 0.200 & 0.725 & 6.982 \\
    \bottomrule
  \end{tabular}
\end{table}

\begin{figure}[t]
  \centering
  \includegraphics[width=\linewidth]{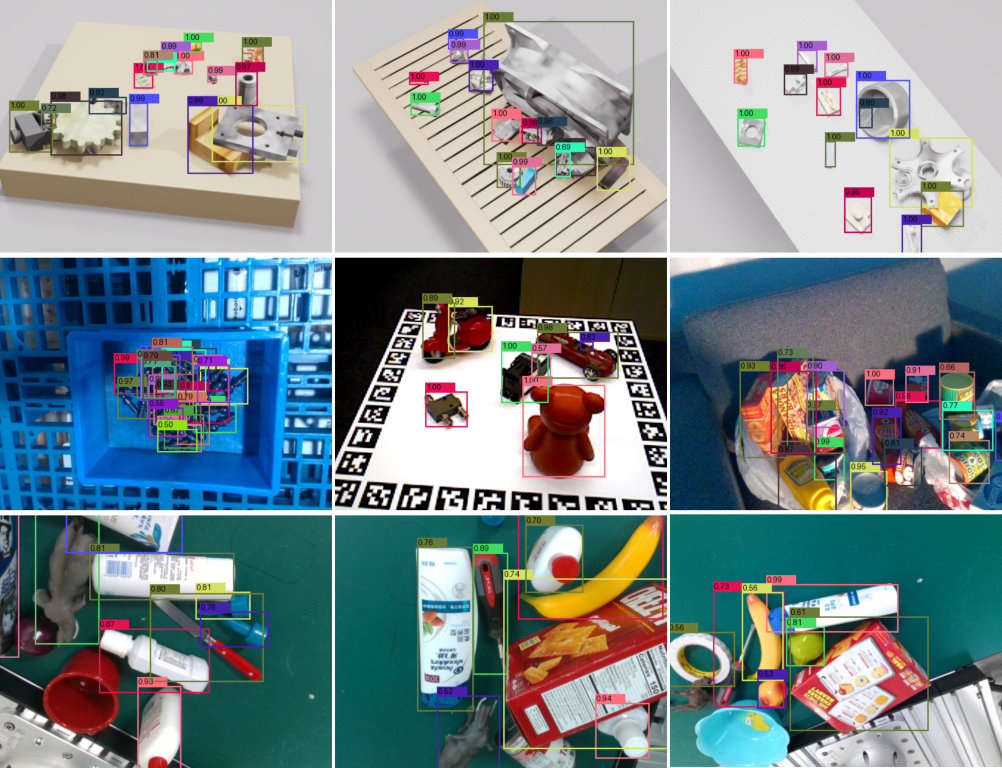}
  \caption{\textbf{Detection Visualization.} Predicted bounding boxes and objectness scores across in-distribution GraspIT (top) \& BOP (mid) and zero-shot GraspNet (bottom).}
  \label{fig:det_vis}
\end{figure}

The detection results in Table~\ref{tab:detection} show that the binary object-agnostic detector achieves AP\,$=0.496$ on in-distribution novel objects and AP\,$=0.475$ on zero-shot GraspNet ($-4.2\%$ relative), demonstrating cross-domain transfer consistent with DINOv2's generalization properties. BOP performance stratifies by object appearance: textured household objects (ycbv: AP\,$=0.794$) vs.\ textureless industrial parts (lm: AP\,$=0.135$). The LineMOD failure (18.6 detections/image for one ground-truth object, $\mathcal{L}_\text{sem}=6.982$) reveals a structural gap for nearly-uniform appearance objects; data augmentation with synthetic textureless objects is a direct remedy. See Fig.~\ref{fig:det_vis} for an illustration of the qualitative results. 

\subsection{Visuophysical Property Estimation}
\label{sec:obj_results}
\begin{table}[h]
  \centering
  \caption{\textbf{Object-Property Losses.} $\dagger$: zero-shot. Shape loss rises $3\times$ from BOP to GraspNet, reflecting shape-vocabulary domain shift. The lower $\mathcal{L}_p$ on BOP reflects its closer distances ($0.3$--$0.8$\,m) vs.\ GraspIT ($0.5$--$1.5$\,m),
    yielding smaller absolute centroid errors under MSE.}
  \label{tab:obj_losses}
  \setlength{\tabcolsep}{4pt}
  \small
  \begin{tabular}{lcccccc}
    \toprule
    \textbf{Dataset}
      & $\mathcal{L}_s\!\downarrow$
      & $\mathcal{L}_p\!\downarrow$
      & $\mathcal{L}_v\!\downarrow$
      & $\mathcal{L}_\mathcal{P}\!\downarrow$
      & $\mathcal{L}_\omega\!\downarrow$
      & Miss\,\% \\
    \midrule
    GraspIT val        & 0.021 & 0.479 & 0.615 & 0.722 & 0.332 & 0.00 \\
    GraspNet$^\dagger$ & 0.061 & 1.718 & 0.557 & 2.330 & 0.358 & 0.02 \\
    BOP val            & 0.010 & 0.158 & 0.679 & 0.399 & 0.380 & 1.64 \\
    \bottomrule
  \end{tabular}
\end{table}

\begin{figure}[t]
  \centering
  \includegraphics[width=\linewidth]{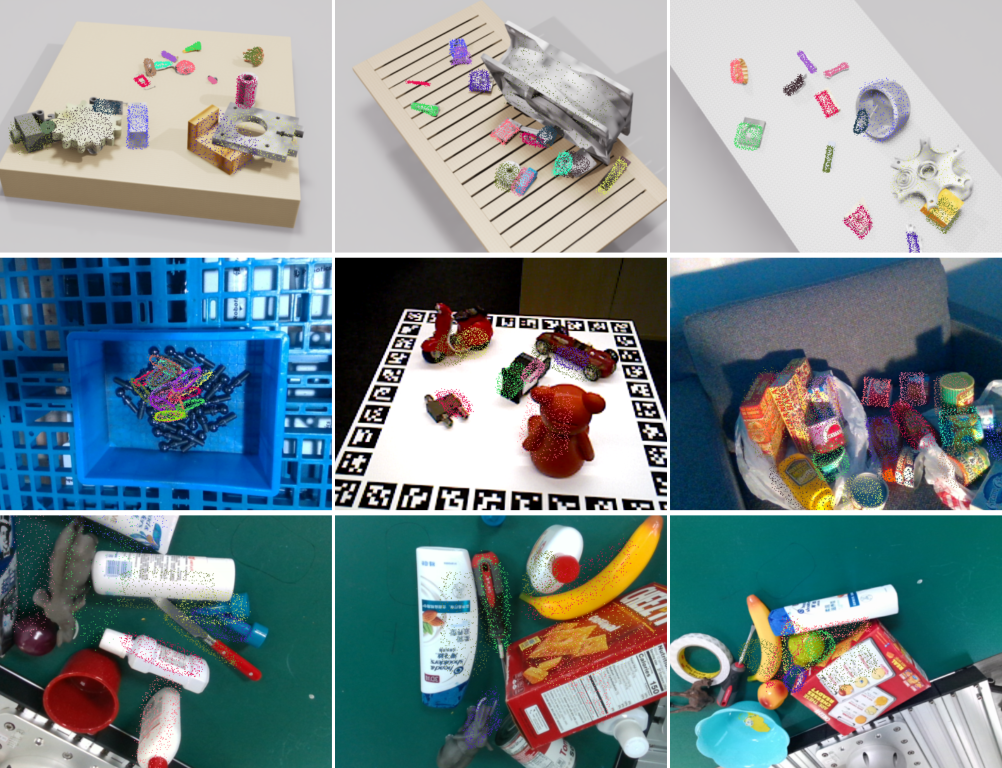}
  \caption{\textbf{Visuophysical Property Visualization.} Per-instance predictions: 3D centroid (cross), scale sphere, and normalized surface point cloud overlaid on RGBD input. In-distribution GraspIT (top) \& BOP (mid) and zero-shot GraspNet (bottom).}
  \label{fig:obj_visuals}
\end{figure}

Scale and position predictions generalize well in-distribution ($\mathcal{L}_s{=}0.021$, $\mathcal{L}_p{=}0.479$) and degrade predictably under domain shift (Table~\ref{tab:obj_losses}). The $3\times$ increase in $\mathcal{L}_\text{shape}$ from BOP to GraspNet reflects that shape priors transfer is reduced to geometries and/or camera settings unseen during training (see Fig.~\ref{fig:obj_visuals}). 

\subsection{6-DoF Grasping Pose Estimation}
\label{sec:grasp_results}

\paragraph{Task Setup.}
A simple baseline Deformable DETR grasp head with optimal-transport (OT) regression loss~\cite{cuturi2013sinkhorn,peyre2019computational} predicts $N_p{=}5$ SE(3) candidate grasps per object slot, consuming both image tokens $\{F_l\}$ and visuophysical tokens $\{\tau_k\}$. The head is trained on GraspIT grasping annotations only, with the same settings as the infusion stages.

\paragraph{Metrics.} $\bar{d}_t$: mean translation error to nearest GT grasp (m); $\bar{d}_\theta$: mean geodesic rotation error ($^{\circ}$); Close\%: fraction of predictions within $\varepsilon_t{=}2$\,cm and $\varepsilon_\theta{=}15^{\circ}$ simultaneously. Note that Close\% measures the geometric quality of pose predictions, not robot execution success; it is not directly comparable to the execution success rates reported by fully in-domain methods such as AnyGrasp~\cite{anygrasp} or Contact-GraspNet~\cite{sundermeyer2021contactgraspnet} which reach success rates of 61\%.

\begin{table}[h]
  \centering
  \caption{\textbf{Grasping: With vs.\ Without Object Tokens.} $\dagger$: zero-shot (GraspNet unseen during training). Comparison is internal (ablation of infusion stage), not against prior art.}
  \label{tab:grasp_ablation}
  \setlength{\tabcolsep}{4pt}
  \small
  \begin{tabular}{llccc}
    \toprule
    \textbf{Dataset} & \textbf{Variant}
      & $\bar{d}_t\!\downarrow$ & $\bar{d}_\theta\!\downarrow$ & \textbf{Close\%}\,$\uparrow$ \\
    \midrule
    GraspIT val
      & w/o Obj.\ tokens & 0.036 & 22.7$^{\circ}$ & 54.7 \\
      & \textbf{w/ Obj.\ tokens}
        & 0.036 & 23.9$^{\circ}$ & \textbf{54.8} \\
    \midrule
    GraspNet$^\dagger$
      & w/o Obj.\ tokens & 0.108 & 53.1$^{\circ}$ & 3.98 \\
      & \textbf{w/ Obj.\ tokens}
        & \textbf{0.094} & \textbf{51.2$^{\circ}$} & \textbf{6.11} \\
    \midrule
    \multicolumn{5}{l}{$\Delta$ (zero-shot, rel.):
      $-12.9\%\,\bar{d}_t$;\ \
      $-3.6\%\,\bar{d}_\theta$;\ \
      $+\mathbf{53.5\%}$ Close\%} \\
    \bottomrule
  \end{tabular}
\end{table}

\paragraph{Analysis.}

\paragraph{Analysis.} The grasping pose estimation results are shown in Table~\ref{tab:grasp_ablation}. On in-distribution GraspIT data, both variants are statistically indistinguishable --- the grasp head learns sufficient geometric reasoning from repeated exposure to training scenes. On zero-shot GraspNet, the object-property head provides a clear, consistent improvement: Close\% rises from $3.98$ to $6.11\%$ ($2.13\,$pp, $+53\%$ relative), translation error falls by $12.9\%$, and orientation error by $3.6\%$. The object-property decoder may act as a \emph{geometric scaffold} by transforming frozen backbone and detection features into explicit, 3D-structured object tokens under Chamfer-distance, position-MSE, and scale-MSE supervision. These losses update only the property decoder; they do not update the backbone or detection stage. The results are therefore consistent with a representation-reorganization effect at the property-decoder level, rather than with the claim that the shared backbone is forced to retain 3D structure. This organization may reduce the grasp head's reliance on appearance-based shortcuts under domain shift.

We acknowledge that $6.11\%$ Close\% is low in absolute terms, reflecting the difficulty of zero-shot SE(3) transfer from GraspIT to GraspNet household scenes with a simple DETR model trained with OT regression. The contribution is not the absolute grasping accuracy but the \emph{additive benefit of the infusion module} in the zero-shot regime.

\paragraph{Ablation: object tokens vs.\ no object tokens.} The paired comparison in Table~\ref{tab:grasp_ablation} shares identical backbone and detection weights across both variants. In-distribution differences are negligible ($\Delta$\,Close\%\,$={-}0.1$\,pp). Under zero-shot conditions, removing the object-property head causes a $35\%$ relative collapse in Close\% ($6.11\%\to3.98\%$) with consistent degradation in translation ($+14.9\%$) and orientation ($+3.7\%$). This in-distribution-neutral / zero-shot-degraded dissociation signals that geometric supervision regularizes the feature space toward transferable 3D representations rather than improving in-distribution curve-fitting.

\subsection{Robotic Policy Learning}
\label{sec:policy_results}

\begin{figure}[h]
    \centering
    \includegraphics[width=1.0\linewidth]{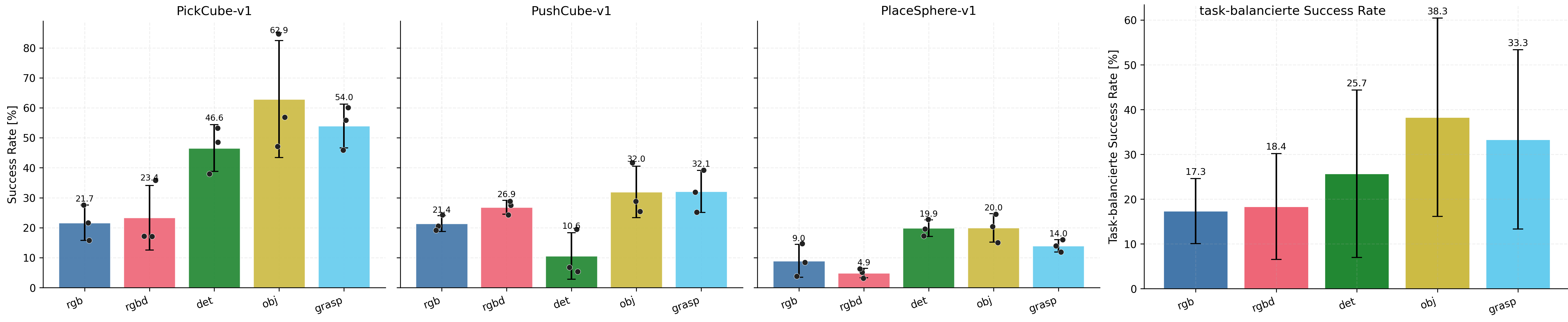}
    \caption{\textbf{Bar Plot illustration of the ManiSkill Policy Evaluation:} Policy results from Table~\ref{tab:policy} for comparison.}
    \label{fig:policyresults}
\end{figure}

\paragraph{Setup.}
A Diffusion Policy~\cite{diffusionpolicy} head (Cross-Attn Transformer-decoder, 8-DoF action) is trained on ManiSkill~\cite{maniskill} demonstrations across three tasks (PickCube ${\sim}1$k, PlaceSphere ${\sim}1$k, PushCube ${\sim}1$k trajectories) for 50 epochs at batch size 64 with original learning rate scheduling. The encoder stack is \emph{frozen} throughout; only the perception projection (${\sim}14$\,M) and diffusion head (${\sim}8.4$\,M) train. Five encoder variants are ablated by progressively adding infusion stages (Table~\ref{tab:policy}). In Fig.~\ref{fig:policyresults} the results are further visualized in a bar plot for illustration of relative comparisons.

\paragraph{Progressive infusion benefit.} In Table~\ref{tab:policy}, adding detection tokens increases the three-task average success rate from $18.37\%$ for the depth variant to $25.68\%$. Adding object-property tokens increases it further to $38.28\%$, which is $20.95\,$pp above the DINOv2-RGB baseline. This ablation is consistent with that the pretrained infusion properties extract beneficial representations from the frozen RGBD encoder layers, which the policy head by itself does not find. Although the RGBD encoders provide feature representations that can be rearranged into property representations (Det, Obj, Grasp), which are beneficial for the policy (see Table~\ref{tab:policy}), the baseline RGB(D) heads by themselves converge to a lower performance --- failing to reach (or emerge) the hidden potential in the feature embeddings. For PickCube, Table~\ref{tab:attention} shows that the mean attention allocated to detection tokens changes from $73.56\%\to29.72\%$ when object-property tokens are added, while object-property tokens receive $49.93\%$. These attention measurements describe allocation patterns but do not by themselves establish which properties cause the performance change. However, this correlation indicates that the property embeddings provide a grounding signal that RGBD or detection token representations do not, which signals towards the geometric scaffold theory yielding better and more robust results.

\begin{table}[t]
  \centering
  \caption{\textbf{ManiSkill Policy Evaluation:} Mean and STD Success Rate [\%] on 1\,000 rollouts over three training runs. Each encoder variant is fully frozen; only the $22$\,M-parameter diffusion head is trained. The pp deltas are compared to the DINOv2-RGB baseline. Bold best results of our ablation.}
  \label{tab:policy}
  \setlength{\tabcolsep}{4pt}
  \small
  \begin{adjustbox}{width=\textwidth,center}
  \begin{tabular}{lcccl}
    \toprule
    \textbf{Encoder} & \textbf{PickCube} & \textbf{PlaceSphere}
      & \textbf{PushCube} & \textbf{Average} \\
    \midrule
    DINOv2-RGB~\cite{DINOv2}
      & $21.67 \pm 5.90$ & $8.97 \pm 5.47$ & $21.37 \pm 2.64$ & $17.33$ \\
    $+$~Depth (VD, frozen)~\cite{koch2025vanishingdepth}
      & $23.37 \pm 10.77$ & $4.87 \pm 1.56$ & $26.87 \pm 2.32$ & $18.37 (+1.04)$ \\
    $+$~Detection
      & $46.57 \pm 7.78$ & $19.90 \pm 2.76$ & $10.57 \pm 7.77$ & $25.68 (+8.35)$ \\
    $+$~Obj.\ Properties
      & $\mathbf{62.90} \pm 19.50$ & $\mathbf{19.97} \pm 4.76$ & $31.97 \pm 8.60$ & $\mathbf{38.28} (+20.95)$ \\
    $+$~Grasp Affordance
      & $53.97 \pm 7.29$ & $13.97 \pm 2.05$ & $\mathbf{32.10} \pm 7.00$ & $33.34 (+16.01)$ \\
    \midrule
    \multicolumn{5}{l}{\small $^\ast$~PickCube: finetuned reference: DINOv2-RGB\,$=34\%$;\ $+$Depth\,(VD)\,$=68\%$.} \\
    \bottomrule
  \end{tabular}
  \end{adjustbox}
\end{table}

\begin{table}[t]
  \centering
  \caption{\textbf{Diffusion Policy Cross-Attention Allocation [\%].} Values are reported as mean $\pm$ variation across three runs. Attention is measured in the final training epoch. RS: robot state; Det: detection tokens; Obj: combined object-attribute tokens; Grasp: grasp-pose tokens. Rows sum approximately to $100\%$, excluding success rate.}
  \label{tab:attention}
  \setlength{\tabcolsep}{3pt}
  \small
  \begin{adjustbox}{width=\textwidth,center}
  \begin{tabular}{lccccccc}
    \toprule
    \textbf{Encoder} & \textbf{Success [\%]} & \textbf{RS}
      & \textbf{RGB} & \textbf{Depth} & \textbf{Det}
      & \textbf{Obj} & \textbf{Grasp} \\
    \midrule
    \multicolumn{8}{c}{\textbf{PickCube}} \\
    \midrule
    DINOv2-RGB
      & $21.67 \pm 5.90$ & $17.40 \pm 0.71$
      & $\mathbf{82.60 \pm 0.71}$
      & --- & --- & --- & --- \\
    $+$Depth
      & $23.37 \pm 10.77$ & $12.28 \pm 1.06$
      & $\mathbf{59.74 \pm 0.57}$ & $27.98 \pm 1.27$ 
      & --- & --- & --- \\
    $+$Detection
      & $46.57 \pm 7.78$ & $6.16 \pm 1.04$
      & $18.42 \pm 1.81$ & $1.85 \pm 1.96$
      & $\mathbf{73.56 \pm 3.13}$ 
      & --- & --- \\
    $+$Obj.\ Properties
      & $\mathbf{62.90} \pm 19.50$ & $4.09 \pm 1.38$
      & $15.73 \pm 5.62$ & $0.52 \pm 0.74$
      & $29.72 \pm 1.92$ & $\mathbf{49.93 \pm 2.67}$
      & --- \\
    $+$Grasp Affordance
      & $53.97 \pm 7.29$ & $2.14 \pm 0.60$
      & $15.47 \pm 4.90$ & $2.05 \pm 1.27$
      & $13.18 \pm 0.70$ & $28.04 \pm 2.39$
      & $\mathbf{39.13 \pm 0.64}$ \\
    \midrule
    \multicolumn{8}{c}{\textbf{PlaceSphere}} \\
    \midrule
    DINOv2-RGB
      & $8.97 \pm 5.47$ & $21.42 \pm 1.60$
      & $\mathbf{78.58 \pm 1.60}$ 
      & --- & --- & --- & --- \\
    $+$Depth
      & $4.87 \pm 1.56$ & $16.29 \pm 2.79$
      & $\mathbf{65.65 \pm 7.97}$ & $18.06 \pm 6.88$ 
      & --- & --- & --- \\
    $+$Detection
      & $19.90 \pm 2.76$ & $4.03 \pm 0.46$
      & $29.56 \pm 9.20$ & $3.65 \pm 2.88$
      & $\mathbf{62.76 \pm 5.95}$
      & --- & --- \\
    $+$Obj.\ Properties
      & $\mathbf{19.97} \pm 4.76$ & $2.49 \pm 0.48$
      & $27.61 \pm 5.80$ & $2.49 \pm 2.09$
      & $27.66 \pm 2.44$ & $\mathbf{39.75 \pm 4.16}$ 
      & --- \\
    $+$Grasp Affordance
      & $13.97 \pm 2.05$ & $2.05 \pm 0.18$
      & $17.90 \pm 2.52$ & $3.46 \pm 1.46$
      & $15.42 \pm 1.39$ & $25.99 \pm 1.97$
      & $\mathbf{35.18 \pm 2.16}$ \\
    \midrule
    \multicolumn{8}{c}{\textbf{PushCube}} \\
    \midrule
    DINOv2-RGB
      & $21.37 \pm 2.64$ & $26.57 \pm 3.74$
      & $\mathbf{73.43 \pm 3.74}$ 
      & --- & --- & --- & --- \\
    $+$Depth
      & $26.87 \pm 2.32$ & $25.50 \pm 0.87$
      & $\mathbf{70.02 \pm 6.61}$ & $4.49 \pm 7.07$
      & --- & --- & --- \\
    $+$Detection
      & $10.57 \pm 7.77$ & $4.60 \pm 1.10$
      & $26.81 \pm 10.96$ & $4.16 \pm 5.29$
      & $\mathbf{64.43 \pm 15.13}$ 
      & --- & --- \\
    $+$Obj.\ Properties
      & $31.97 \pm 8.60$ & $1.91 \pm 0.54$
      & $23.86 \pm 5.99$ & $2.39 \pm 1.26$
      & $25.64 \pm 1.59$ & $\mathbf{46.20 \pm 4.31}$ 
      & --- \\
    $+$Grasp Affordance
      & $\mathbf{32.10} \pm 7.00$ & $1.19 \pm 0.32$
      & $17.85 \pm 6.16$ & $5.22 \pm 3.71$
      & $15.24 \pm 4.61$ & $22.77 \pm 2.94$
      & $\mathbf{37.74 \pm 2.80}$ \\
    \bottomrule
  \end{tabular}
  \end{adjustbox}
\end{table}

\paragraph{Finetuning Necessity?} The frozen depth adapter alone adds on average a $1.04\,pp$ on the ManiSkill tasks. When the RGB and Depth Backbones are finetuned on PickCube, success increases from RGB $21\%\to34\%$ and Depth ($23\%\to68\%$), confirming RGB and Depth become increasingly useful after distribution alignment. On PickCube, the frozen object-property variant achieves $62.90 \pm 19.50\%$ over three runs, with a best run of $84.7\%$ outperforming the finetuned Depth ($68\%$), while preserving cross-task generalization --- highlighting that an infusion pretraining is able to rearrange the frozen RGBD features yielding higher task success rates than a full finetuning did.  

\paragraph{Is the comparison fair? Parameter count and new modalities.} Gains could arise from additional capacity, the depth modality, or the infusion objectives. The depth-only variant increases the three-task average from 17.33\% to 18.37\%, while adding detection and object-property stages increases it further to 38.28\%. However, adding grasp-affordance tokens via the additional ${\sim}120$\,M parameters reduces the average from 38.28\% to 33.34\%, showing that adding another frozen stage does not necessarily improve performance --- quality is necessary and more important than quantity.

\paragraph{Grasp affordance token degradation.} Adding grasping tokens reduces ManiSkill task success from $38.28\%$ to $33.34\%$ despite encoding additional physical information. Here we think two mechanisms compound. First, \emph{solution-space bias}: the diffusion head allocates $35-39\%$ of attention to grasp tokens (Table~\ref{tab:attention}), displacing the spatial reasoning on Obj from $(39\%-49\%)\to(22\%-28\%)$ that correlated with the $+$Obj success gain. However, these grasp tokens have limited zero-shot generalization (Close\%\,$=6.11\%$; \S\ref{sec:grasp_results}). Second, \emph{token instability under distribution shift}: the policy learns to decode the structural patterns in the training grasp distribution (orientation clusters, approach modes), but this structure shifts substantially on unseen ManiSkill scenes, causing rollout collapse. This result suggests that adding a token stream does not necessarily improve downstream performance. Limited transfer of grasp predictions and changes in attention allocation are possible explanations, but further experiments are needed to establish their roles.

This is the WYSIATI failure mode at the infusion level: tokens that appear informative during training but do not generalize will corrupt downstream policies at deployment. This motivates a design principle: \textbf{only inject tokens whose zero-shot generalization is independently verified.} Object position, scale, and shape satisfy this criterion (Table~\ref{tab:obj_losses}); grasping affordance does not as well.

\begin{table}[t]
  \centering
  \caption{\textbf{Depth Contribution by Decoder Head (\%).} The object-property head consistently uses more depth-derived projected feature energy than the grasp-pose head. $\dagger$: zero-shot.}
  \label{tab:depth_contribution}
  \setlength{\tabcolsep}{5pt}
  \small
  \begin{tabular}{lccc}
    \toprule
    \textbf{Head} & \textbf{GraspIT} & \textbf{GraspNet$^\dagger$} & \textbf{BOP} \\
    \midrule
    Pose, without object properties & 38.4 & 37.6 & 42.5 \\
    Pose, with object properties    & 39.5 & 37.7 & 41.6 \\
    Object-property head            & \textbf{45.8} & \textbf{45.0} & \textbf{48.5} \\
    \bottomrule
  \end{tabular}
\end{table}

\paragraph{Depth-grounded object processing.} The object-property head consistently assigns a larger projected contribution to depth features than either grasp-pose head, including on zero-shot GraspNet (see Table~\ref{tab:depth_contribution}). In contrast, adding the object-property stage changes the pose head's direct RGBD routing only marginally. This supports the interpretation that infusion improves transfer by providing structured, depth-grounded object tokens, rather than by changing how the grasp head directly reads the frozen feature maps.

\paragraph{GraspIT as a bound on grasping generalization.} The grasping head is trained on GraspIT only, limiting generalization via three structural factors: \emph{(i)}~sim-to-real appearance gap; \emph{(ii)}~parallel-jaw gripper scope (gripper geometry varies across ManiSkill tasks); \emph{(iii)}~ABC object vocabulary excludes articulated, deformable, and highly symmetric objects. A larger, more domain-diverse grasp dataset could be the highest-leverage improvement to both grasping and policy results.

\section{Discussion}
\label{sec:discussion}

\paragraph{Significance and scope.} The primary contribution is the \emph{additive, modular benefit} of infusion learning in the frozen-encoder zero-shot regime. A $2.13\,$pp Close\% gain on zero-shot grasping and $20.95\,$pp average policy improvement are consistent and explainable by the geometric scaffold of the object-property head.

\paragraph{On absolute performance vs.\ paradigm evidence.} We deliberately do not claim state-of-the-art performance on the individual benchmarks we evaluate. Specialized methods that are fully finetuned on each domain --- AnyGrasp~\cite{anygrasp} and Contact-GraspNet~\cite{sundermeyer2021contactgraspnet} for GraspNet-1B, SCFlow and ZEBRAPose~\cite{BoP23,ZebraPose} for BOP, Depth Anything V2/3~\cite{depthanythingv2,depth_anything_v3} for depth, and task-specific policies such as DP3D~\cite{DP3D} or OpenVLA~\cite{openvla} for ManiSkill --- achieve substantially higher absolute numbers. We include these state-of-the-art references as context, not as direct baselines: they use large, task-tailored datasets, finetune the encoder end-to-end, and often employ heavy post-processing, whereas our encoder stack remains frozen and is trained on GraspIT and BOP. The objective of this work is \emph{not} to close every performance gap, but to test whether infusion learning produces any coherent change in generalization behavior at all. The consistent pattern we observe --- negligible effect in-distribution, but measurable gains in zero-shot regimes and across tasks when object-property heads are present --- is an initial, but not yet definitive, indicator that infusion learning is a promising direction. The statistical significance and effect sizes are not overwhelming; they are, however, robust enough across detection, SE(3) grasping, and policy learning to justify treating infusion learning as a new training paradigm in need of further, larger-scale investigation rather than as an one-off architectural trick.

\paragraph{Limitations.} \emph{(i)~Representation bottleneck.} Infusion operates on frozen features; information discarded upstream (e.g., fine surface texture for friction estimation) cannot be recovered. \emph{(ii)~Uniform-density CoM.} The centroid approximates CoM exactly only for homogeneous objects; true CoM requires density annotations or inertial identification from trajectories. \emph{(iii)~Convex shape bias.} Fibonacci-sphere initialization biases predictions toward convex geometry; thin, L-shaped, and re-entrant objects are under-reconstructed. \emph{(iv)~Textureless failure.} LineMOD (AP\,$=0.135$) exposes a structural detection gap for near-uniform appearance; synthetic textureless augmentation is a direct remedy. \emph{(v)~Parallel-jaw scope.} All GraspIT annotations assume parallel-jaw grippers; other end-effectors require new annotation pipelines. \emph{(vi)~No temporal reasoning.} Single-frame inference cannot recover occluded geometry or track sub-goal progress; V-JEPA-style temporal integration~\cite{vjepa2} would break this ceiling. \emph{(vii)~Token stability prerequisite.} Tokens whose zero-shot distribution is unstable can corrupt downstream policies (\S\ref{sec:policy_results}); independent domain-robustness validation is required before deployment.

\paragraph{Future visuophysical properties.} The five implemented properties are the maximal set derivable from RGBD frames and rigid-body CAD geometry without additional sensing. Natural extensions include: true CoM (inertial identification), surface friction (material classification + tribology databases), mass (physical weighing), deformability (FEM simulation), and affordance regions (contact simulation). Each follows the same template: define a differentiable loss, add a sub-token to the property decoder, train with backbone frozen. The modular architecture accommodates incremental extension without retraining existing heads.

\paragraph{Why not simply finetune the backbone?} Finetuning corrupts pretrained generalization~\cite{cripple_foundationmodels,knowledgeinsulation}. The PickCube RGBD-finetuned result ($68\%$) vs.\ the best frozen $+$Obj ($84.7\%$) shows that frozen infusion can outperform finetuning even on the task used for finetuning, while remaining reusable across ManiSkill, GraspNet, and BOP without retraining.

\paragraph{Proof-of-concept.} Taken together, the presented modules furnish a proof-of-concept for infusion learning: a frozen encoder enriched with metric depth and object-centric physical tokens behaves differently under domain shift than a purely semantic encoder. We observe higher average policy success with object-property tokens and a zero-shot grasping improvement under a frozen upstream stack. The present controls suggest that adding depth or additional tokens alone does not guarantee improvement, but they do not rule out capacity, architecture, or training-data effects. These are \emph{signals}, not yet conclusive proofs, that modular physical pretraining can reshape the trade-offs between robustness and specialization in robot perception. The significance is therefore qualitative rather than quantitative: we regard this work as opening a training-design space and providing initial evidence that it contains useful points, not as exhausting that space or settling on a final recipe. Subsequent work should stress-test infusion learning under larger datasets, more diverse objects, temporal models, and full VLA/world-model integration to determine how far this paradigm can be pushed and under what conditions its benefits outweigh its costs.

\section{Conclusion}
\label{sec:conclusion}
We presented \textbf{infusion learning}, a modular pretraining paradigm that injects five visuophysical object-world properties into a frozen RGBD encoder via a hierarchical Deformable DETR latent-space module. Trained on GraspIT~\cite{koch2026graspit}, the infused object tokens improve zero-shot 6-DoF grasping $3.98\to6.11$ by $2.13\,$pp (Close\%) and frozen-encoder policy learning $17.33\%\to38.28\%$ by $20.95\,$pp on average over DINOv2-RGB. A paired ablation --- in-distribution-neutral, zero-shot-degraded --- highlights the object-property head as the source of transfer; controls for parameter count and depth modality signal that the gain is correlated to the geometric supervision. These results show initial evidence for an approach that operationalize the WYSIATI axiom: grounded physical object knowledge should be explicitly infused and do not deliberately emerge from downstream task supervision alone. The infusion framework is backbone-agnostic and directly composable with VLA and world-model architectures as an upstream perception layer.

%
%
{
    \small
    \bibliographystyle{splncs04}
    \bibliography{main}
}

\end{document}